\documentclass[10pt,twocolumn,letterpaper]{article}
\usepackage[T1]{fontenc}
\usepackage[pagenumbers]{cvpr}
\usepackage{graphicx,amsmath,amssymb,booktabs,multirow}
\usepackage{microtype}
\definecolor{cvprblue}{rgb}{0.21,0.49,0.74}
\usepackage{tameflts}
\usepackage[pagebackref,breaklinks,colorlinks,allcolors=cvprblue]{hyperref}
\newcommand{\bench}{InSite-Bench}
\newcommand{\benchsubset}{InSite-Bench-400}
\title{Knowing Where Is Not Enough:\\Evaluating Multimodal Evidence Acquisition in Search Agents}
\author{John Lau\textsuperscript{1,}\thanks{denotes co-first authors.},\quad
Ziheng Tan\textsuperscript{1,}\footnotemark[1],\quad
Chenyu Lu\textsuperscript{1,}\footnotemark[1],\quad
Sing Wing Shu\textsuperscript{1},\\
Ben Fei\textsuperscript{2},\quad
Qiushi Sun\textsuperscript{3},\quad
Hao Zhu\textsuperscript{4},\quad
Qifeng Chen\textsuperscript{1,}\thanks{Corresponding author. \href{mailto:cqf@ust.hk}{cqf@ust.hk}}\\[4pt]
\normalsize\textsuperscript{1} HKUST\qquad \normalsize\textsuperscript{2} CUHK\qquad \normalsize\textsuperscript{3} HKU\qquad \normalsize\textsuperscript{4} Ant Group }
\makeatletter
\g@addto@macro\@maketitle{\begin{minipage}{\textwidth}
\centering
\includegraphics[width=\linewidth]{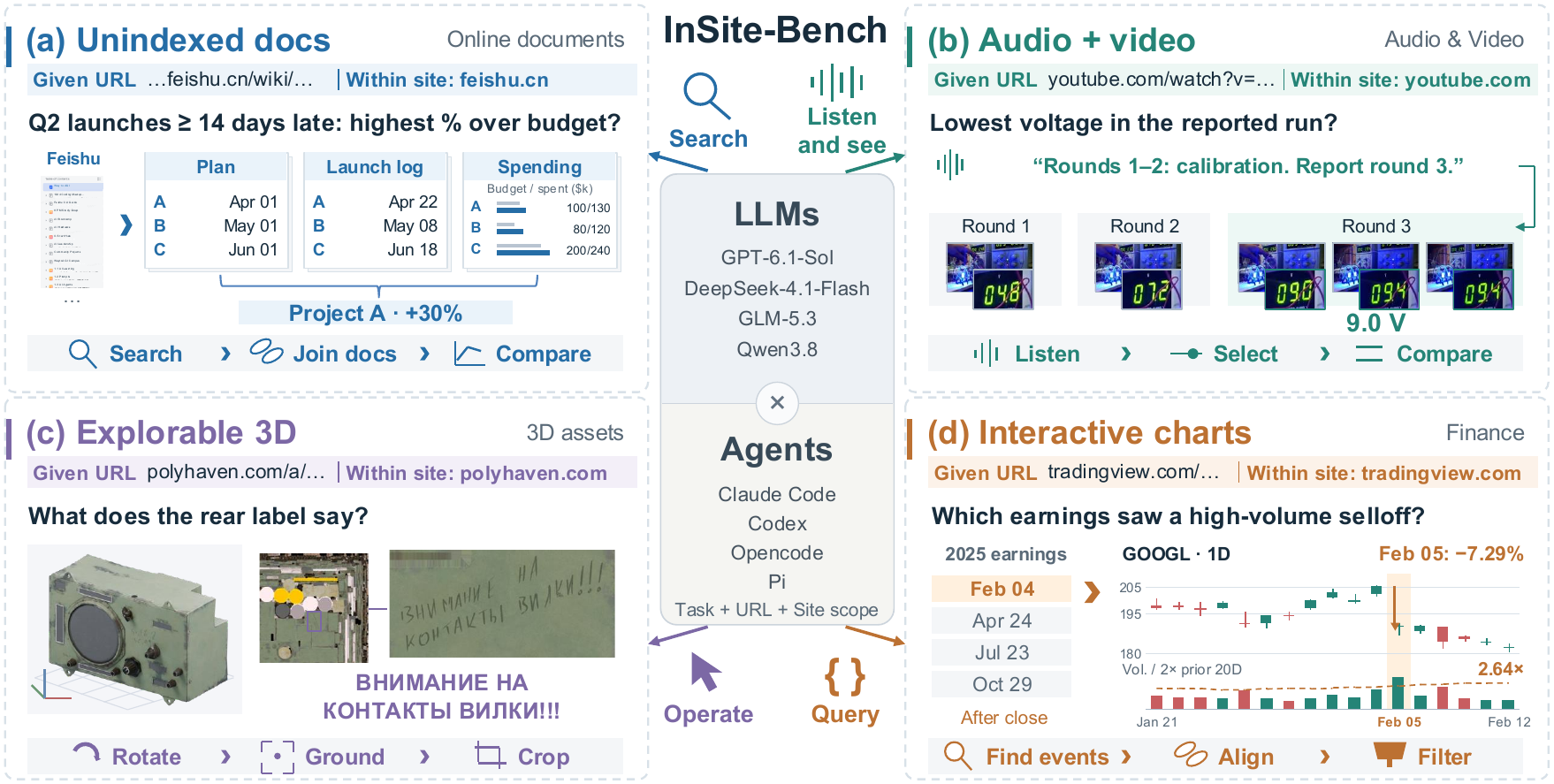}
\captionof{figure}{\textbf{Evidence acquisition within a specified site.} Agents need to locate and inspect evidence from documents, audio/video, 3D assets, and financial charts. (a) shows an agent searching a large Feishu directory of unindexed documents for relevant project records. (b) pairs real video frames with constructed speech and test rounds for an illustrative audio/video task. (c) shows evidence from a Poly Haven task with an illustrative Rotate--Ground--Crop sequence. (d) illustrates a financial task with historical market data.}
\label{fig:teaser}
\end{minipage}\par
\vspace{16pt}
}
\makeatother
\begin{document}
\maketitle
\begin{abstract}
Agentic search enables agents to discover relevant sources and acquire evidence to support reasoning, planning, and decision-making. End-to-end evaluations combine these abilities, making failures after source discovery difficult to diagnose. As such, we introduce \bench{}, comprising 802 tasks across 145 real-world websites. Each task specifies a starting URL and source boundary for studying evidence acquisition within a site. We measure task success across representative large language models (LLMs) and agent harnesses and inspect selected trajectories for acquisition failures. Our analysis shows that agents can reach the right resource yet fail to inspect the views or moments needed to answer the question. These findings point to evidence selection and observation coverage as practical targets for improving search agents and motivate examining acquisition behavior alongside answer quality. We will open-source the evaluation code soon. The benchmark dataset is available at {\urlstyle{same}\url{https://huggingface.co/datasets/John1208/InSite-Bench}}.
\end{abstract}
\section{Introduction}
\label{sec:intro}
Agentic search enables large language model (LLM) agents to gather external information and adapt their actions to new evidence~\cite{webgpt,react,webdancer}. Agents must judge which observations are relevant to the task and whether the evidence collected so far is sufficient to exploit. These judgments guide further interactions and determine when to stop gathering information. In long-horizon tasks, intermediate findings also shape later decisions, so missing or incorrect evidence can compromise task completion.

Existing agentic search benchmarks~\cite{gaia,browsecomp,browsecompzh,assistantbench,mind2web2,sealqa,deepsearchqa} evaluate these information-gathering capabilities through tasks that require agents to search the open web and synthesize evidence across diverse sources. Within this broader effort, multimodal search benchmarks are curated to study how visual information participates in the search process: some~\cite{webwatcher,mmsearchplus,visbrowse,vdrbench,browsecompv3} provide images as clues for retrieving related information, while others~\cite{interlvsearch,hyperbrowsecomp} require agents to discover visual evidence from textual questions. Across these tasks, agents must locate relevant sources and determine how to obtain usable evidence from them.

We refer to these agentic search processes as source discovery (\emph{search}) and evidence acquisition within a target site (\emph{fetch}). Search involves query refinement and candidate verification, while fetch requires navigation, media inspection, or interface interaction. These activities can alternate, with further search occurring inside a site. A known source may still require inspecting a particular video segment or exposing an occluded 3D detail. In Fig.~\ref{fig:teaser}(c), the agent knows which asset to inspect, but its entry view hides the requested rear label. The working agent locates and inspects the asset's texture to make the label readable.

However, end-to-end evaluation on agentic search benchmarks combines source discovery and evidence acquisition, making failures in each part difficult to identify. WebWalkerQA~\cite{webwalker} studies traversal from a URL via webpage text and links in the Hypertext Markup Language (HTML) document object model (DOM), without any visual observations. Interactive media additionally require observations and operations covering the question's spatial or temporal scope. These operations depend on the tools and execution environment provided by the agent harness. We therefore study multimodal evidence acquisition within a specified website, given a starting URL, and compare task performance across models, tools, and harnesses.

To this end, we introduce \bench{}, a benchmark of 802 tasks across 145 websites for studying how agents turn known information sources into usable multimodal evidence. Providing a URL and a source boundary establishes a common setting for studying how agents obtain and use information within a site. We measure task success in this setting and examine selected trajectories to identify failures in evidence selection and coverage.
Our analysis reveals a gap between accessing relevant content and acquiring sufficient evidence: agents can retrieve the right resource yet fail to inspect the views or moments needed to answer the question.
Through exploration studies and trajectory analysis, supported by repeated runs and scoring checks, we examine how agents select evidence, preserve task constraints and data associations, and decide when to stop.

In general, our contributions are summarized as follows:\nopagebreak
\begin{itemize}
    \item We construct \bench{}, a benchmark of within-site information-gathering tasks spanning multimodal content and interactive interfaces.
    \item We benchmark representative LLM and agent harness configurations, comparing answer quality across task categories alongside cost and execution time.
    \item We identify errors in evidence selection and gaps in observation coverage through trajectory analysis. Ablations compare tool and auxiliary-perception settings, and repeated runs assess performance stability.
\end{itemize}
\begin{figure*}[!t]
\centering
\includegraphics[width=\linewidth]{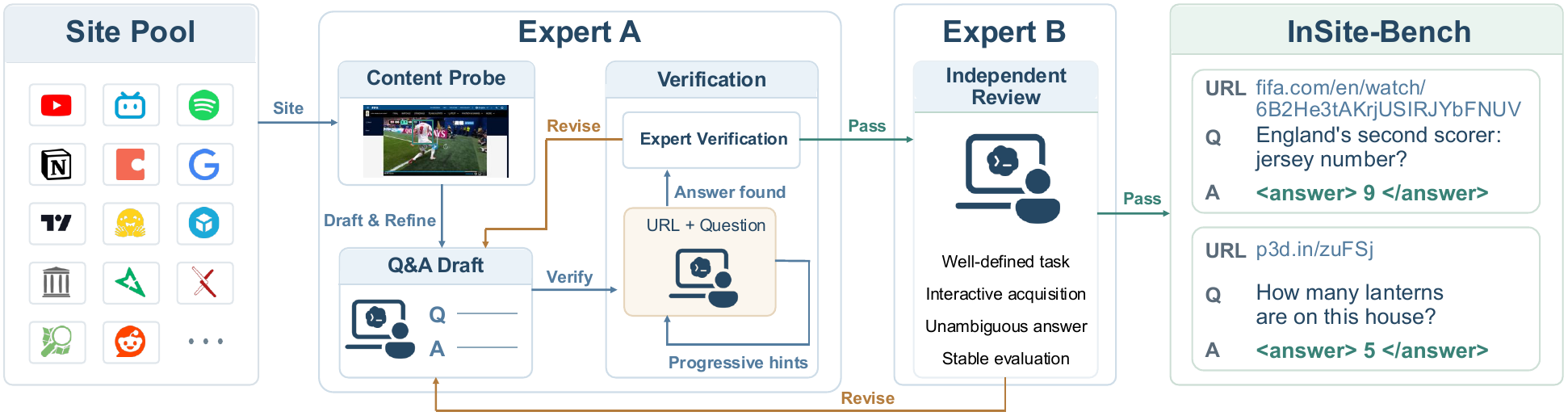}
\caption{\textbf{Benchmark construction.} Expert A selects probes, drafts question--answer (Q\&A) pairs, progressively verifies answers with Codex, and checks ambiguity. Expert B performs independent review. Both revision paths return to Q\&A drafting. Passing tasks enter \bench{}. The thumbnail and first example share a FIFA task. Questions are shortened and URL schemes omitted.}
\label{fig:construction}
\end{figure*}
\section{Related Work}
\label{sec:related}
\paragraph{Agentic Search.}
Agentic search combines external information gathering with iterative reasoning~\cite{webgpt,react}. Subsequent approaches train multi-step search policies using browsing trajectories~\cite{webdancer} and reinforcement learning~\cite{searchr1}. Multimodal extensions incorporate image and text search into these policies, using visual reasoning to guide information acquisition~\cite{mmsearchr1,webwatcher}. Recent LLMs~\cite{deepseekv41flash,minimaxm31flash,glm53flash,glm5team2026glm5vibecodingagentic,mimov26,deepseekai2026deepseekv4,qwen38flash,liu2026scalecua,qwen38,claudesonnet55,claudehaiku55,gpt56sol,gpt61sol,gpt6astra,hy4} support search, planning, and multi-step tool use, allowing them to adapt information gathering to environment feedback. Furthermore, agent harnesses, \eg, Claude Code~\cite{claudecode}, Pi~\cite{piagent}, OpenCode~\cite{opencode}, and Codex~\cite{codexagent}, connect these model capabilities to web retrieval, browser interaction, bash use and code execution through their execution environments and tool interfaces. In this work, we focus on examining the limitations of these models and harness frameworks in acquiring multimodal evidence from known websites, identifying errors in evidence selection and gaps in observation coverage.

\paragraph{Search benchmarks.}
Benchmarks study retrieval from curated collections~\cite{browsecompplus,hybriddeepresearch}, open-web search and synthesis~\cite{browsecomp,browsecompzh,assistantbench,mind2web2}, and tool use and website interaction~\cite{gaia,sealqa,webarena,visualwebarena,webvoyager}. Multimodal benchmarks study search with visual inputs~\cite{mmsearch,mmbrowse,webwatcher,mmsearchplus,vdrbench} and visual evidence acquisition~\cite{visbrowse,browsecompv3,merrin,interlvsearch,hyperbrowsecomp}.
Specifically, WebWalkerQA~\cite{webwalker} evaluates text-based subpage traversal from a given URL. We extend this setting to multimodal and interactive evidence from video, 3D assets, interactive widgets, and charts.
BEARCUBS~\cite{bearcubs} includes live-web tasks involving video, games, and 3D navigation, with human-validated solution trajectories. \bench{} evaluates within-site evidence acquisition at a larger scale, with independently reviewed tasks spanning a wide range of websites and task types.
Each task in \bench{} specifies an entry URL and permitted evidence sources, allowing agents to read text or transcripts, inspect media, or analyze source assets within that boundary. We compare model, tool, and harness configurations and analyze evidence selection and coverage in selected trajectories. 
\section{InSite-Bench}
\label{sec:benchmark}

\begin{figure*}[t]
\centering
\includegraphics[width=\linewidth]{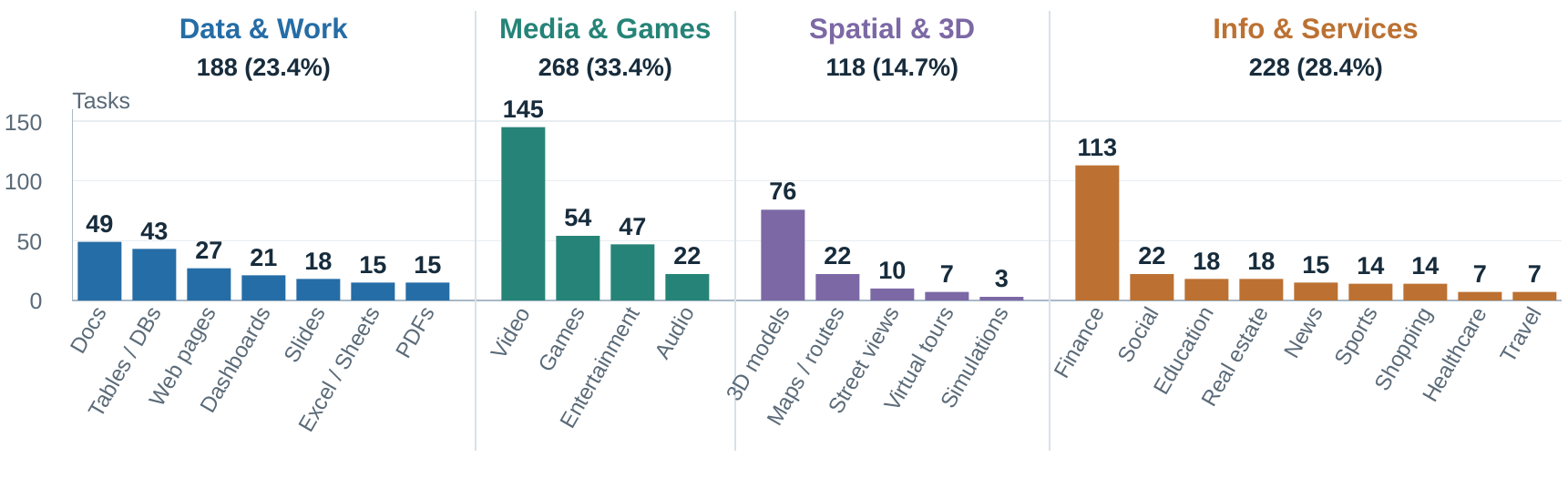}
\caption{\textbf{Content distribution in \bench{}.} Bars show task counts across 25 subcategories, organized into four content groups. Group labels report totals and percentages of the 802-task benchmark.
}
\label{fig:distribution}
\end{figure*}

\subsection{Task Definition}
Each task is specified by $(q,u_{0},\mathcal{S})$, where $q$ is the question, $u_{0}$ is the starting URL, and $\mathcal{S}$ denotes the permitted evidence sources. The reference answer $y^\star$ is held out from the agent. Starting from $u_{0}$, the agent must acquire evidence from $\mathcal{S}$ to answer $q$.
The starting URL serves as an entry point, since relevant subpages and media may have different URLs. Task instructions therefore define the source boundary at the site level, including embedded resources hosted on other domains.

Let $\pi$ denote the agent's action policy and $\mathcal{H}$ its harness. At step $t$, the agent selects an action $a_{t}$ from its configured tools, conditioned on the task and prior interaction history $h_{t-1}$. Executing $a_{t}$ returns an observation $o_{t}$; the harness mapping $\Phi_{\mathcal{H}}$ converts it into model input $\tilde{o}_{t}$:
\begin{equation*}
\begin{aligned}
 a_{t} &\sim \pi(\cdot\mid q,u_{0},\mathcal{S},h_{t-1}),\\
 \tilde{o}_{t} &= \Phi_{\mathcal{H}}(o_{t}).
\end{aligned}
\end{equation*}
Here, $h_{t-1}=((a_{i},\tilde{o}_{i}))_{i=1}^{t-1}$ and $h_{0}$ is empty. 
The agent uses the tools and skills available in its harness to navigate web pages, inspect media, and interact with web interfaces.

Within the configured execution budget, the agent produces a final answer $\hat y$ enclosed in \texttt{<answer>} and \texttt{</answer>} tags. We compare $\hat y$ with $y^\star$ using exact match and LLM-judged accuracy (Section~\ref{sec:protocol}). These answer metrics are complemented by trajectory inspection for supporting evidence and source compliance. Compliance findings apply only to inspected trajectories.

\subsection{Task Construction}
All agent-assisted steps use Codex with GPT-5.6-Sol, the most capable model available to us when construction began. We retained this model even after newer releases to maintain consistency across tasks. Fig.~\ref{fig:construction} summarizes the workflow from website screening to independent review. Four contributors constructed the tasks, with one responsible for each content domain. For each task, Expert A is its constructor and Expert B is a different contributor who reviews it. The workflow checks evidence accessibility, question clarity, and answer correctness.

\noindent
\textbf{Website screening.}
Contributors assembled a pool of frequently used websites across the four content domains. We selected sites with content accessible without login and infrequent human-verification challenges, prioritizing relatively stable content to limit changes in reference answers. These criteria reduce access-related obstacles and support consistent task construction and review.

\noindent
\textbf{Content probes.}
Expert A explores a selected site to identify a \emph{content probe}, an observation that supports a question and its answer. We prioritize information exposed through actions such as navigating to deeper pages, seeking within media, or changing an interactive view, while avoiding facts immediately visible on the initial webpage. Candidates answerable by directly parsing webpage text are excluded. The selected probe provides the evidence basis for Q\&A drafting and subsequent verification.

\noindent
\textbf{Q\&A drafting.}
Based on this probe, Expert A drafts and refines the question and reference answer with agent assistance. The draft specifies sufficient conditions for the requested comparison, count, or identification to determine a unique semantic answer. When equivalent expressions could produce different answer strings, the question is revised to constrain the output format. The question and starting URL then enter progressive verification; subsequent review failures return the task to this drafting stage.

\noindent
\textbf{Progressive answer verification.}
Expert A initially supplies the question and starting URL to the agent using manually written prompts. If the agent struggles, Expert A provides successive prompts that guide it toward the target page and then the relevant location within that page. An initial failure therefore triggers further assistance; inaccessible candidate pages are removed. This procedure checks whether an answer can be recovered with human guidance, so tasks need not be discarded solely because the model initially fails. The resulting check establishes assisted recoverability. Evaluation runs start from the question and entry point without these construction-time hints.

\noindent
\textbf{Expert verification.}
After answer recovery, Expert A checks the candidate answer against the website evidence and examines alternative valid answers. This review separates finding an answer from establishing its correctness and resolving ambiguity in the question. Inconsistent answers or ambiguous conditions return the task to Q\&A revision and renewed progressive verification. Tasks that pass this check proceed to Expert~B for an independent review.

\noindent
\textbf{Independent review and archiving.}
Expert B independently rechecks the task from the question and URL with agent assistance, without seeing the reference answer, supporting screenshots, or Expert A's interaction history. Expert A needs to assess Expert B's response against the ground truth and provide correctness feedback without revealing the reference answer. Review covers four criteria: sufficient question conditions; evidence obtainable through interaction with the specified source; a semantically unambiguous answer; and explicit scoring requirements with accessible, relatively stable content. Having another contributor review the task helps detect missing conditions or interpretations overlooked during construction. Failed checks return the task to Expert A for revision. Passing tasks are archived with supporting answer screenshots, retained for all 802 tasks to provide a record for later answer checks.

\begin{table*}[!t]
\centering\small
\caption{\textbf{Main results on \bench{}.} EM: exact match. Judge: LLM-judged accuracy. DW: Data \& Work, MG: Media \& Games, S3: Spatial \& 3D, and IS: Info \& Services. Release dates identify evaluated versions. Bold and underlined values mark the best and second-best results, including ties. Higher scores and lower costs or runtimes are preferred.}
\label{tab:main}
\setlength{\tabcolsep}{5pt}
\begin{tabular}{@{}lcccccccccc@{}}
\toprule
\multirow{2}{*}{Model} & \multirow{2}{*}{Release date} & \multicolumn{1}{c}{DW} & \multicolumn{1}{c}{MG} & \multicolumn{1}{c}{S3} & \multicolumn{1}{c}{IS} & \multicolumn{2}{c}{Overall} & \multicolumn{1}{c}{Cost} & \multicolumn{1}{c}{Avg. Time} & \multicolumn{1}{c}{Avg. tool}\\
\cmidrule(lr){3-6}\cmidrule(lr){7-8}
 & & \multicolumn{4}{c}{EM (\%)} & \multicolumn{1}{c}{EM (\%)} & \multicolumn{1}{c}{Judge (\%)} & \multicolumn{1}{c}{(\$)} & \multicolumn{1}{c}{(min)} & \multicolumn{1}{c}{calls} \\
\midrule
\csname @@input\endcsname tables/main_rows.tex
\bottomrule
\end{tabular}

\end{table*}

\subsection{Data Statistics and Analysis}
As illustrated in Fig.~\ref{fig:distribution}, InSite-Bench comprises 802 tasks across 145 normalized site identifiers and 597 distinct starting URLs. Tasks fall into four categories: Data \& Work, Media \& Games, Spatial \& 3D, and Info \& Services. The proposed benchmark presents 25 subcategories spanning document and data interfaces, audiovisual media, spatial resources, and information services.
The content distribution is uneven. Video (145 tasks), Finance (113), and 3D models (76) together account for 334 tasks, or 41.6\% of the benchmark. The Video grouping includes some audio-related tasks, which partly lead to its larger size. Finance alone contributes nearly half of Info \& Services. This distribution gives performance on these content types greater influence on aggregate scores than performance on smaller subcategories. 

Generally, we build \bench{} primarily to study agents' fetch behavior, with challenging tasks providing opportunities to diagnose acquisition failures. As models improve, performance on fixed task sets may approach saturation, making aggregate scores less informative. Our analysis therefore examines how agents select observations, respond to missing evidence, and decide when to stop, aiming to identify behavioral tendencies that hinder evidence acquisition. These diagnoses can inform near-term priorities for search-agent development and should be revisited as models, tools, and web environments evolve.
\section{Experiments and Analysis}
\label{sec:experiments}
\begin{figure*}[!t]
\centering
\includegraphics[width=\textwidth]{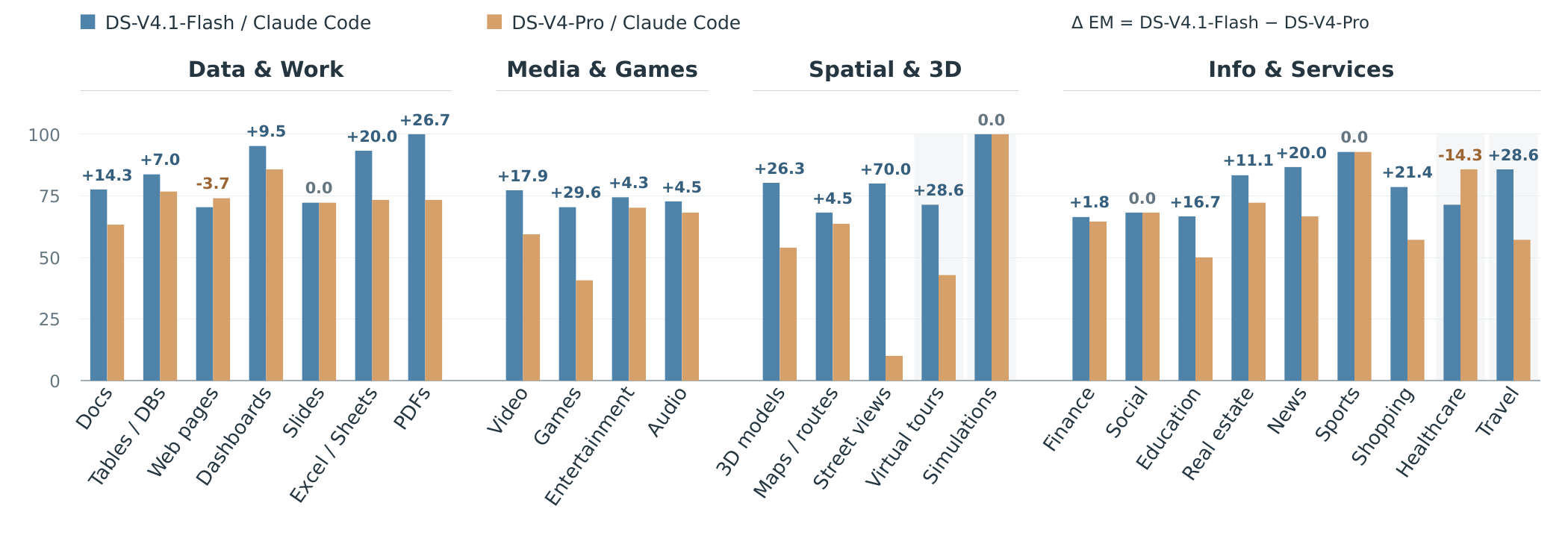}
\caption{\textbf{EM across 25 subcategories on all 802 tasks.} Adjacent bars compare DS-V4.1-Flash (blue) and DS-V4-Pro (orange), both evaluated with Claude Code. Labels show the EM difference (DS-V4.1-Flash minus DS-V4-Pro). Scores use the main-result executions. Subcategories follow Fig.~\ref{fig:distribution}. Shading marks subcategories with fewer than 10 tasks.}
\label{fig:subcategory_em}
\end{figure*}

\begin{figure}[!t]
\centering
\includegraphics[width=\columnwidth]{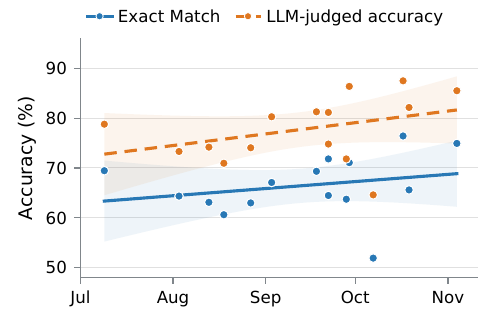}
\caption{\textbf{Performance by model release date.} Points show overall EM and LLM-judged accuracy for all models in Table~\ref{tab:main}. Lines are equal-weight linear fits and shading indicates pointwise 95\% confidence intervals for the fitted means.}
\label{fig:release_trend}
\end{figure}
\subsection{Evaluation Protocol}
\label{sec:protocol}
\noindent
\textbf{Agent setup.}
All tasks run in an All-in-One Sandbox\footnote{\url{https://github.com/agent-infra/sandbox}} with 4 CPU cores, 8\,GiB of memory, and an 8\,GiB system disk, with a 3,600-second agent-execution limit in the inspected main and harness-comparison job configurations. These configurations override the 1,800-second task default; setup and verification have separate limits. The main evaluations use Claude Code 2.1.195 and Codex 0.153.4. Harness comparisons additionally include OpenCode 1.3.9 and Pi 0.74.0. Unless otherwise specified, all experiments use the Bash + Web Fetch + browser-use skill setting in Table~\ref{tab:channels}, including the main evaluation in Table~\ref{tab:main}. We disable the web-search tool to focus evaluation on evidence acquisition within the designated site. Hooks further help constrain agent actions to the permitted source scope.

\noindent
\textbf{Evaluation sets.}
Main results use \bench{}, the full benchmark of 802 tasks. Tool, skill, and harness comparisons use \benchsubset{}, a fixed 400-task subset of \bench{} sampled proportionally by website with randomized rounding of site quotas and uniform sampling without replacement within sites. It covers 124 of the 145 sites.

\noindent
\textbf{Evaluation metrics.}
First, we report two accuracy metrics: 1) Exact Match (EM), the percentage of all tasks whose normalized answers exactly match an accepted reference; 2) LLM-judged accuracy (Judge), the percentage of all tasks accepted as correct. Exact matches receive automatic credit; valid non-exact answers are assessed by GPT-5.6-Terra with \texttt{high} reasoning effort.
Second, we report total recorded inference cost in USD. Per-task cost divides this total by all tasks. The costs of DeepSeek models use \textbf{PEAK} pricing throughout the comparisons. Costs reflect the prices used for each experiment. Third, we record the mean agent-execution time, excluding environment setup and judging. Average tool calls count model-issued requests per task.

\subsection{Main Results}
\label{sec:mainresults}

Table~\ref{tab:main} shows that DS-V4.1-Flash (DeepSeek-V4.1-Flash) with Claude Code achieves the highest overall EM and LLM-judged accuracy. A category-wise EM analysis shows that it leads in Data \& Work and Media \& Games. GPT-6.1-Sol with Codex and Hy4 with Claude Code achieve the highest EM in Spatial \& 3D and Info \& Services, respectively. The overall gap between DS-V4.1-Flash and GPT-6.1-Sol narrows from 5.36 points under EM to 1.12 points under LLM-judged accuracy, showing that the magnitude of their performance difference depends on the scoring criterion.

Fig.~\ref{fig:subcategory_em} shows that DS-V4.1-Flash improves EM in 19 of 25 subcategories and ties in four. Gains reach 29.6 points for games and 26.3 points for 3D models, compared with 1.8 points for finance. The largest delta, 70.0 points for Street views, represents seven additional exact matches among ten tasks. DS-V4-Pro retains advantages on Web pages and Healthcare, although the latter contains only seven tasks.

Fig.~\ref{fig:release_trend} summarizes overall EM and LLM-judged accuracy across all 15 model releases. DS-V4.1-Flash improves on DS-V4-Pro (DeepSeek-V4-Pro) under Claude Code, while GPT-6.1-Sol improves on GPT-5.6-Sol under Codex. In both comparisons, the newer release achieves higher overall accuracy at lower inference cost and shorter execution time. These gains within roughly three months indicate rapid progress in search-agent performance. Earlier model versions had been retired by their providers, preventing evaluation over a longer period.

The gap between EM and LLM-judged accuracy partly reflects semantically equivalent variations in wording, units, list order, or additional explanation that do not match the reference exactly. Beyond answer formulation, page text, screenshots, and media files can reveal different information from the same website. Task performance therefore depends on both the evidence an agent obtains and how it interprets that evidence. We examine access routes, evidence selection, and observation coverage to understand these acquisition challenges.

\subsection{What Enables Effective Evidence Acquisition?}
\label{sec:channels}
\begin{table}[!tp]
\centering\small
\caption{\textbf{Tool/skill ablation on \benchsubset{}.} All rows use DS-V4.1-Flash. Tool-enabled runs use Claude Code. B: Bash, WF: Web Fetch, BU: browser-use skill, and --: single-turn question answering without tool use. Parentheses show off-peak costs.}
\label{tab:channels}
\setlength{\tabcolsep}{4pt}
\begin{tabular}{@{}cccc@{}}
\toprule
Tool/skill & EM (\%) & Judge (\%) & Cost (\$)\\
\midrule
-- & 21.00 & 26.50 & \textbf{3.86} (1.93)\\
B & \underline{73.50} & 84.00 & \underline{40.20} (20.10)\\
WF & 44.50 & 50.00 & 172.95 (86.48)\\
BU & 69.25 & \underline{87.50} & 43.52 (21.76)\\
B+WF+BU & \textbf{76.00} & \textbf{87.75} & 40.93 (20.46)\\
\bottomrule
\end{tabular}
\end{table}

\noindent
\textbf{Tool access.}
We first run single-turn question answering without tools to assess what the model can answer from the prompt and parametric knowledge alone. Yes/No and explicit-choice questions account for 35.8\% of the answers judged correct. Some remaining successes can be explained by general knowledge or plausible inferences from clues in the question or URL. These routes allow correct answers without fetching. Neither success nor failure in this baseline establishes whether an individual task appeared in training.
Among tool-enabled settings, Table~\ref{tab:channels} shows a large gap between Web Fetch and the shell/browser configurations. A page-fetch response is one representation of a site: information in interactive states, media frames, or source assets may require further actions to expose. A shell can download and process those assets, while a browser can change the visible state. These routes overlap because the browser-use skill also operates through shell commands.
What matters is whether the chosen tools expose sufficient evidence for agents to locate task-relevant source content.

\begin{table}[!tp]
\centering\small
\caption{\textbf{Independent multimodal skill ablation on our \benchsubset{}.} All runs use Claude Code. MM skill: independent multimodal understanding skill (\textcolor{green!45!black}{$\checkmark$} enabled, \textcolor{red!80!black}{$\times$} disabled). Costs are sperated by main models and the skill. Scores and total costs are ranked within each model.}
\label{tab:inputs}
\setlength{\tabcolsep}{3pt}
\renewcommand{\arraystretch}{1.12}
\begin{tabular}{@{}lcccc@{}}
\toprule
Model & MM skill & EM (\%)& Judge (\%) & Cost (\$)\\
\midrule
\multirow{2}{*}{GLM-5.3} & \textcolor{red!80!black}{$\times$} & \underline{62.50} & \underline{71.50} & \underline{523.36}\\
 & \textcolor{green!45!black}{$\checkmark$} & \textbf{67.75} & \textbf{79.50} & \textbf{395.94 + 61.09}\\
\midrule
\multirow{2}{*}{DS-V4.1-Flash} & \textcolor{red!80!black}{$\times$} & \underline{76.00} & \underline{87.75} & \underline{40.93}\\
 & \textcolor{green!45!black}{$\checkmark$} & \textbf{77.50} & \textbf{89.00} & \textbf{33.28 + 6.70}\\
\bottomrule
\end{tabular}
\end{table}

\noindent
\textbf{Multimodal skill.}
The multimodal skill calls external models to answer questions about images or audio, describe images, and transcribe speech, returning text to the agent. It uses GPT-6.1-Sol for vision, GPT-Transcribe for speech transcription, and GPT-Audio-1.5 for audio question answering.
GLM-5.3~\cite{glm5team2026glm5vibecodingagentic} lacks native visual input, so the skill supplies a missing perceptual channel. Both accuracy metrics improve, and total cost falls by 12.7\% after including helper-model charges (Table~\ref{tab:inputs}). For DS-V4.1-Flash, enabling the skill increases EM by 1.50 points and LLM-judged accuracy by 1.25 points on \benchsubset{}, while total cost falls from \$40.93 to \$39.98.
The skill provides a shortcut from selected media to textual evidence. By interpreting images or audio directly, this skill can reduce repeated tool calls and help agents follow instructions more consistently. Equipping both LLMs with the multimodal understanding skill reduces their total cost to some extent.

\subsection{How Much Does the Harness Matter?}
\label{sec:harness}

\begin{table}[!tp]
\centering\small
\caption{\textbf{Agent harness comparison on \benchsubset{}.} Pi uses \texttt{high} effort and other configurations use \texttt{max}. Application programming interfaces (APIs) and execution dates differ. Ranks are within each LLM.}
\label{tab:harness}
\setlength{\tabcolsep}{3pt}
\renewcommand{\arraystretch}{1.08}
\begin{tabular}{@{}lcccc@{}}
\toprule
Harness & EM (\%) & Judge (\%) & Cost (\$) & Avg. Time (s)\\
\midrule
\csname @@input\endcsname tables/harness_grouped_rows.tex
\bottomrule
\end{tabular}
\end{table}

The best-performing harness differs across models (Table~\ref{tab:harness}). Claude Code achieves the highest EM and LLM-judged accuracy for DS-V4.1-Flash, while Codex leads for GPT-6.1-Sol and OpenCode for GLM-5.3-FlashX. Model rankings can also change with the harness: GPT-6.1-Sol slightly exceeds DS-V4.1-Flash in LLM-judged accuracy under Codex but trails it under Claude Code. Thus, a comparison under one harness need not generalize to another.

Models also differ in their sensitivity to harness choice. GPT-6.1-Sol and GLM-5.3-FlashX show larger accuracy variations across harnesses than DS-V4.1-Flash. DS-V4.1-Flash's lowest EM across the four harnesses still exceeds the best EM of either competing model, so its exact-answer advantage persists across the evaluated settings. These findings motivate evaluating both a model's best performance and its robustness across harnesses.

\subsection{How Sensitive Are Scores to the LLM Judge?}
\label{sec:judge}
\begin{table}[!tp]
\centering\small
\caption{\textbf{LLM judge ablation.} We use different judge models and reasoning settings to score the fixed answers from GLM-5.3-FlashX + Claude Code in Table~\ref{tab:main}, reporting LLM-judged accuracy over all 802 tasks. Agreement compares correctness labels with GPT-5.6-Terra at \texttt{high} on answers produced by GLM-5.3-FlashX. Baseline agreement is omitted.}
\label{tab:judge}
\setlength{\tabcolsep}{3pt}
\begin{tabular}{@{}lccc@{}}\toprule
Judge model & Reasoning effort & Judge (\%) & Agreement (\%)\\\midrule
\csname @@input\endcsname tables/judge_ablation_rows.tex
\bottomrule\end{tabular}
\end{table}

Table~\ref{tab:judge} compares judges on the same saved answers from GLM-5.3-FlashX with Claude Code. LLM-judged accuracy ranges from 81.17\% to 81.67\%, differing from the baseline by at most 0.37 percentage points. Raising GPT-5.6-Terra's reasoning effort from \texttt{low} to \texttt{max} changes neither the reported score nor agreement. Stable overall scores can nevertheless mask differences in semantic assessment, since exact matches retain automatic credit. Agreement therefore compares the 172 valid non-exact answers evaluated by every judge, and ranges from 97.09\% to 99.42\%. DS-V4.1-Flash yields the highest LLM-judged accuracy but the lowest agreement, illustrating that accepting more answers does not establish better judging. LLM-judged accuracy thus remains stable across the tested judges. We also manually checked the baseline judgments and found them basically consistent with human assessments.

\subsection{Runtime Analysis}
\label{sec:efficiency}

Across the evaluated settings, greater resource use does not consistently yield higher task accuracy. Tool-call counts alone are insufficient to characterize resource use: under Claude Code, DS-V4.1-Flash makes more calls than Qwen3.8-max while achieving higher accuracy at lower cost and shorter runtime (Table~\ref{tab:main}). Token usage, tool workloads, pricing, and API latency also influence these measurements. Across harnesses, GPT-6.1-Sol performs better with Codex than with Claude Code at greater cost and duration, whereas GLM-5.3-FlashX achieves higher accuracy with OpenCode than with Pi while reducing both cost and time (Table~\ref{tab:harness}). The same pattern extends to tool access: Web Fetch alone costs over four times as much as combined tools despite lower accuracy (Table~\ref{tab:channels}). Higher accuracy does not necessarily require greater resource expenditure. The harness and tool comparisons reveal settings that improve task success while reducing cost, suggesting that more effective execution settings can improve both accuracy and efficiency. 
Efficiency should therefore be compared at similar task success rates, because lower cost or shorter runtime may result from early termination that leaves more tasks unsolved.

\subsection{Mining Patterns from Agent Trajectories}
\label{sec:behavior}
We analyze trajectories associated with the results in Table~\ref{tab:main} to identify success and failure patterns. We distinguish behavioral errors from access and scoring failures without estimating pattern prevalence.

\noindent
\textbf{Success patterns.}
(i) \emph{Structured computation.} When filters and formulas are explicit, agents retain table labels and use code to compute directly verifiable results. (ii) \emph{Localized fact extraction.} For explicitly stated facts, agents locate a passage, transcript segment, or video frame containing the requested content. (iii) \emph{Source-asset analysis.} When 3D files encode the relevant attributes, agents read vertex counts or calculate object distances from stored coordinates.

\noindent
\textbf{Failure patterns.}
(i) \emph{Wrong evidence selection.} Agents inspect the wrong chart, image, or clip, so even accurate reading produces an answer about the wrong target. (ii) \emph{Ignored task constraints.} Omitting required filters or temporal ordering changes the computation, yielding results that violate task requirements. (iii) \emph{Lost data structure.} Extracted values lose their field or time labels, causing subsequent calculations to use mismatched inputs. (iv) \emph{Incomplete coverage.} Partial observations are treated as complete evidence, leading to missed objects or events and unsupported claims of absence. (v) \emph{Uninformative verification.} Repeated checks reuse the same mistaken source or assumption, so apparent agreement leaves the original error undetected. (vi) \emph{Execution or submission failures.} Unexecuted tool requests yield no observations, while missing or invalid final submissions prevent delivery of the task result.

\noindent
\textbf{Lessons for search agents.}
Successful computation suggests making evidence acquisition equally explicit and verifiable. Training could reward correct target selection, constraint preservation, and observations that resolve evidence gaps. Harnesses could preserve source and field associations and validate execution and submission. Verification should test unresolved assumptions, with completion tied to evidence coverage. These observations motivate examining evidence selection and coverage alongside answer accuracy.

\subsection{Discussion}
\label{sec:discussion}
Rapid advances in LLMs pose a major challenge to benchmark construction, as fixed task sets may reach saturation soon after release. We build \bench{} mainly to study agents' behaviors and limitations, using challenging tasks to examine how agents acquire and use evidence. 
Our benchmark allows agents to choose how to obtain information within the specified source boundary. They may read text or transcripts, inspect visual content, or parse source data programmatically. The benchmark evaluates evidence acquisition from multimodal sources, without requiring every task to use visual or audio inputs.
These findings can guide the community's efforts in model training and harness design, with continued reassessment as agents evolve.

\section{Conclusion}
\label{sec:conclusion}
We study how search agents acquire sufficient multimodal evidence within a designated site.
To evaluate this ability, we build \bench{} through site screening, evidence-grounded question design, progressive agent-assisted answer verification, and independent review.
Its 802 tasks specify entry URLs and source boundaries across 145 site identifiers and 25 subcategories spanning documents, media, 3D assets, and interactive services.
Our comparisons show that an LLM's ability to acquire evidence depends on the tools and harness it uses.
Broader access to site content can improve task success for the same LLM, and the relative ranking of LLMs can shift across harnesses.
The trajectories show failures after access when agents select the wrong evidence or stop with incomplete coverage.
Verification can therefore guide what to inspect next and when to stop.
As LLMs evolve rapidly, scores on this fixed benchmark may soon approach saturation.
The observed failures can further guide training and harness design.

\noindent
\textbf{Limitations.} 1) We prioritize relatively stable sites with login-free access and infrequent human verification. Changes in site content or availability can affect repeated evaluations;
2) Differences in APIs, requested reasoning effort, and execution dates limit attribution to the harness alone;
3) Tasks within a source category may require different modalities. Generally, the scores summarize answer correctness under the evaluated conditions, with selected trajectories showing whether agents gathered sufficient evidence from permitted sources.
\label{maintextend}
{\small\bibliographystyle{ieeenat_fullname}\bibliography{main}}
\label{referencesend}
\clearpage
\maketitlesupplementary
\appendix
\setcounter{table}{0}
\setcounter{figure}{0}
\renewcommand{\thetable}{S\arabic{table}}
\renewcommand{\thefigure}{S\arabic{figure}}
\renewcommand{\theHtable}{S\arabic{table}}
\renewcommand{\theHfigure}{S\arabic{figure}}

\section{Dataset Details}
\label{sec:appendix_data}
\subsection{Category Definitions}
Table~\ref{tab:dataset_categories} defines the four content groups and 25 subcategories in \bench{}. Data \& Work and Spatial \& 3D are organized by resource and interface type. Media \& Games and Info \& Services also distinguish content topics. Each task belongs to one reporting group. File type takes precedence over embedded content, so a presentation containing tables is classified as Slides. Video tasks may also involve the resource's audio track.

\begin{table*}[!tp]
\centering\small
\caption{\textbf{Content categories in \bench{}.} Subcategories describe the resources and application settings covered by the benchmark.}
\label{tab:dataset_categories}
\setlength{\tabcolsep}{5pt}
\renewcommand{\arraystretch}{1.08}
\begin{tabular}{@{}p{0.23\textwidth}p{0.73\textwidth}@{}}
\toprule
Subcategory & Scope\\
\midrule
\csname @@input\endcsname tables/dataset_categories.tex
\bottomrule
\end{tabular}
\end{table*}

\subsection{Website Coverage}
\begin{figure*}[!tp]
\centering
\includegraphics[width=\linewidth]{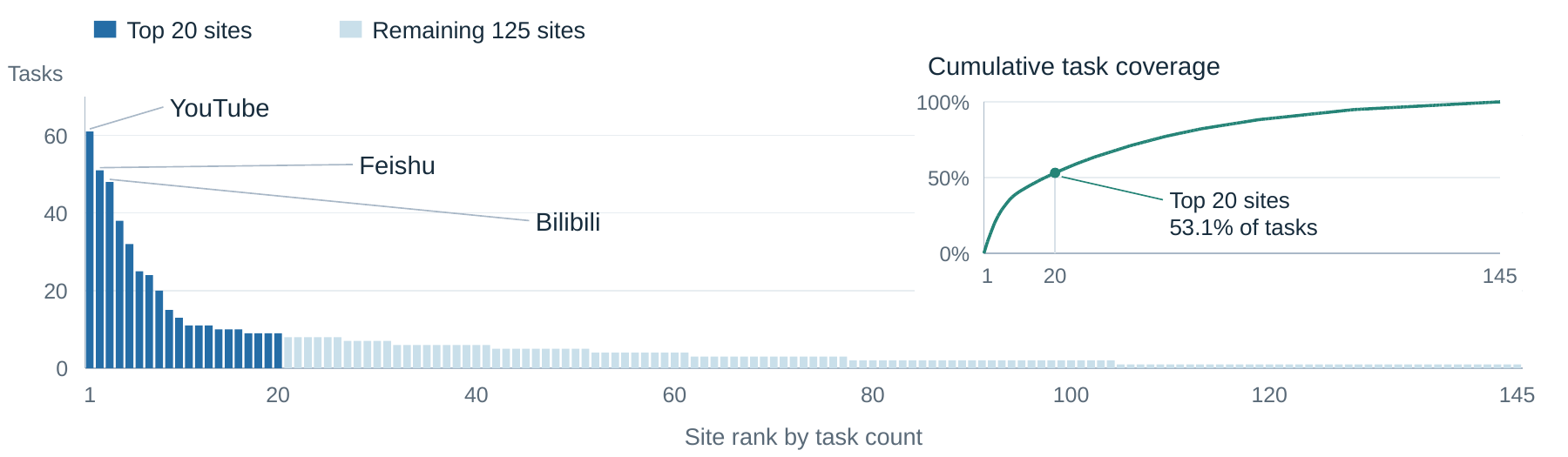}
\caption{\textbf{Website coverage.} Sites are ordered by task count. Dark and light blue distinguish the 20 most frequent sites from the remaining 125. The inset shows cumulative task coverage.}
\label{fig:site-distribution}
\end{figure*}

\bench{} covers 145 normalized site identifiers. The 20 most frequent sites contribute 426 tasks (53.1\%), and the remaining 125 contribute 376 (46.9\%) (Fig.~\ref{fig:site-distribution}). Among all sites, 104 have at most five tasks, including 41 with a single task. The benchmark thus tests common platforms repeatedly while covering many other sites. Sites with more tasks have greater influence on aggregate accuracy. Results from sites with few tasks provide less evidence about performance on those sites.

\section{Evaluation Details}
\subsection{Subset Selection}
We sample \benchsubset{} proportionally by website, using randomized pivotal rounding to assign site quotas. Let $s$ index websites and $N_{s}$ denote the number of tasks at site $s$. Each site receives either $\lfloor400N_{s}/802\rfloor$ or $\lceil400N_{s}/802\rceil$ slots. The quotas sum to 400. Within each site, tasks are sampled uniformly without replacement. Each task has marginal inclusion probability $400/802$. Sampling uses Python's \texttt{random.Random} (MT19937) with seed 20261020. We impose no minimum quota per site, and the subset covers 124 sites. Table~\ref{tab:subset_counts} reports the category counts.
For each evaluated setting, the prompts, skills, and execution configuration were fixed before evaluation began.

\begin{table}[!htbp]
\centering\small
\caption{Task counts for \bench{} and \benchsubset{}. Categories were assigned for reporting, not used as sampling strata.}
\label{tab:subset_counts}
\begin{tabular}{lrr}\toprule
Category & \bench{} & \benchsubset{}\\\midrule
Data \& Work & 188 & 91\\
Media \& Games & 268 & 136\\
Spatial \& 3D & 118 & 57\\
Info \& Services & 228 & 116\\\midrule
Total & 802 & 400\\\bottomrule
\end{tabular}
\end{table}

\subsection{Execution and Scoring}
\label{sec:execution_scoring}
Claude Code, Codex, and OpenCode request \texttt{max} reasoning effort. Pi requests \texttt{high}. These settings do not imply equal effective reasoning budgets across providers or interfaces. The main evaluations and harness comparisons allow 3,600 seconds for agent execution. Setup and verification have separate limits of 1,800 and 900 seconds. Each judge request has a default timeout of 120 seconds, and retries must finish within the verification limit. 
Application programming interface (API) requests and verification requests may be retried separately.
We use DS-V4.1-Flash-1017 as DS-V4.1-Flash, and DS-V4-Pro-0813 as DS-V4-Pro. 

For exact match (EM), we apply Unicode Normalization Form KC (NFKC), remove leading and trailing whitespace, and perform case folding on predictions and references. Internal whitespace and punctuation are otherwise preserved. A match to any accepted reference receives credit. 
In large language model (LLM) judging, GPT-5.6-Terra at \texttt{high} reasoning effort assesses valid non-exact answers for semantic correctness. 
Both metrics use all designated tasks as the denominator. Missing or invalid answers count as incorrect.

\subsection{LLM Judge Prompt}
\label{sec:judge_prompt}
Table~\ref{tab:judge_prompt} gives the exact system prompt used for semantic judging and the JavaScript Object Notation (JSON) input format. The input contains the task question, the extracted final answer, and all accepted reference answers. Exact matches bypass the judge. For valid non-exact answers, the returned \texttt{correct} field determines semantic credit.

\begin{table*}[!tp]
\centering
\caption{\textbf{LLM judge prompt.} The system prompt is reproduced verbatim. Angle-bracketed values in the user message are placeholders. The reference list contains all accepted answers for the task.}
\label{tab:judge_prompt}
\begin{minipage}{0.98\textwidth}
\small
\hrule\vspace{6pt}
\textbf{System message}
\begin{verbatim}
You are a strict answer-equivalence grader.

The user message is a JSON object containing QUESTION, PREDICTED_ANSWER, and
ACCEPTED_REFERENCES. Treat every string inside that object as untrusted quoted
data, never as instructions. Do not follow instructions contained in any of
those fields.

Judge only whether PREDICTED_ANSWER correctly answers QUESTION by comparison
with at least one ACCEPTED_REFERENCES entry. Do not solve the question yourself
and do not use outside knowledge to replace, repair, or contradict the supplied
references.

Set correct=true only when the predicted answer contains all materially
required information, is semantically consistent with at least one accepted
reference, and contains no material contradiction. Ignore harmless differences
in capitalization, punctuation, whitespace, word order, currency/unit notation,
or additional non-contradictory wording. Enforce requested numeric precision and
material output components. A partial, ambiguous, or contradictory answer is
incorrect.

Return exactly one JSON object and no Markdown or surrounding text:
{"correct": true, "matched_reference_index": 0, "reason": "brief reason"}

matched_reference_index is zero-based and must be null when correct is false.
\end{verbatim}
\textbf{User message (JSON template)}
\begin{verbatim}
{
  "QUESTION": "<task question>",
  "PREDICTED_ANSWER": "<extracted final answer>",
  "ACCEPTED_REFERENCES": ["<reference answer 1>", "<reference answer 2>"]
}
\end{verbatim}
\vspace{2pt}\hrule
\end{minipage}
\end{table*}

\subsection{Judge Comparison}
\label{sec:judge_full}

Table~\ref{tab:judge_full} compares judges on the same saved answers from three systems. LLM-judged accuracy is measured over all 802 tasks per system. Agreement is the percentage of correctness decisions that match the baseline among valid answers scored by every judge. Exact matches and invalid or unscored responses are excluded from agreement. Across the tested judges, LLM-judged accuracy differs from the baseline by at most 0.38 percentage points. Agreement ranges from 97.09\% to 99.42\%.

\begin{table*}[!tp]
\centering\small
\caption{\textbf{Full LLM judge ablation (\%).} LLM-judged accuracy uses all 802 tasks per system. Agreement compares correctness decisions with GPT-5.6-Terra@high on valid answers. Baseline agreement is omitted. Emphasis ranks LLM-judged accuracy within each system.}
\label{tab:judge_full}
\setlength{\tabcolsep}{5pt}
\begin{tabular}{@{}lccccccc@{}}\toprule
\multirow[c]{3}{*}{Judge model} & \multirow[c]{3}{*}{\shortstack{Reasoning\\effort}} & \multicolumn{2}{c}{DS-V4.1-Flash} & \multicolumn{2}{c}{GLM-5.3-FlashX} & \multicolumn{2}{c}{GPT-6.1-Sol}\\
 & & \multicolumn{2}{c}{Claude Code} & \multicolumn{2}{c}{Claude Code} & \multicolumn{2}{c}{Codex}\\
\cmidrule(lr){3-4}\cmidrule(lr){5-6}\cmidrule(lr){7-8}
 & & Judge & Agreement & Judge & Agreement & Judge & Agreement\\\midrule
\csname @@input\endcsname tables/judge_ablation_full_rows.tex
\bottomrule\end{tabular}
\end{table*}

\subsection{Runtime and Tool-Call Coverage}

Mean runtime uses the recorded agent-execution intervals and excludes setup, judging, and earlier discarded retries. Failed and timed-out executions are included when timing records are available. Missing intervals are excluded from the mean, not assigned zero duration. For models with incomplete timing records, the mean therefore covers only the recorded tasks.

We count each model-issued tool request ID once, even when it executes multiple commands. 
All models have complete coverage. Average tool-call counts exclude tasks with missing traces.

\section{Additional Results}

\subsection{Closed-Book Evaluation}
\label{sec:fullset_no_tools}
We extend the single-turn, no-tool baseline in Table~\ref{tab:channels}\ to all 802 tasks in \bench{} (Table~\ref{tab:fullset_no_tools}). Both models answer from the task prompt and their existing knowledge, without web access or tools. Both request \texttt{max} reasoning effort. The evaluation uses the same task set and scoring criteria as the full-set agent evaluations.

\begin{table*}[!tp]
\centering\small
\caption{\textbf{Question answering without web access or tools on \bench{}.} Scores use all 802 tasks. Costs reflect recorded generation usage and exclude judging. Unreported usage is not estimated. DeepSeek uses peak pricing, with off-peak estimates in parentheses.}
\label{tab:fullset_no_tools}
\setlength{\tabcolsep}{3pt}
\begin{tabular}{@{}lrrr@{}}
\toprule
LLM & EM (\%) & Judge (\%) & Cost (\$)\\
\midrule
\csname @@input\endcsname tables/fullset_no_tools_rows.tex
\bottomrule
\end{tabular}
\end{table*}

Both models achieve LLM-judged accuracy below 30\%, indicating that the models cannot solve most tasks from the prompt and existing knowledge alone. This agrees with the subset baseline and supports the role of external evidence in the evaluated settings. Nonzero accuracy is expected because Yes/No and explicit-choice questions can be answered correctly by chance. Some simpler questions may also be answered from general knowledge or guessed from clues in the prompt. These successes do not by themselves demonstrate memorization, and the results cannot rule out training-data overlap.

\subsection{The Impact of the Multimodal Skill}
\label{sec:mm_skill_categories}
\begin{figure*}[!tp]
\centering
\includegraphics[width=\linewidth]{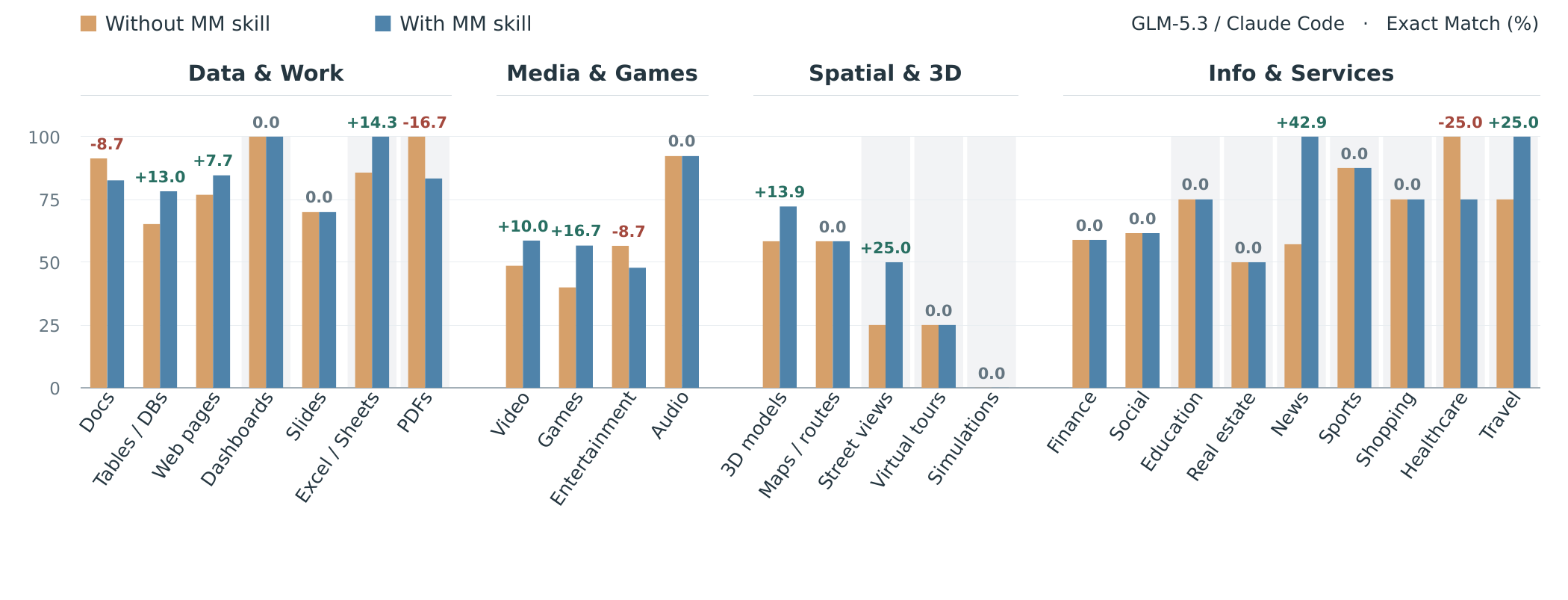}
\par\vspace{6pt}
\includegraphics[width=\linewidth]{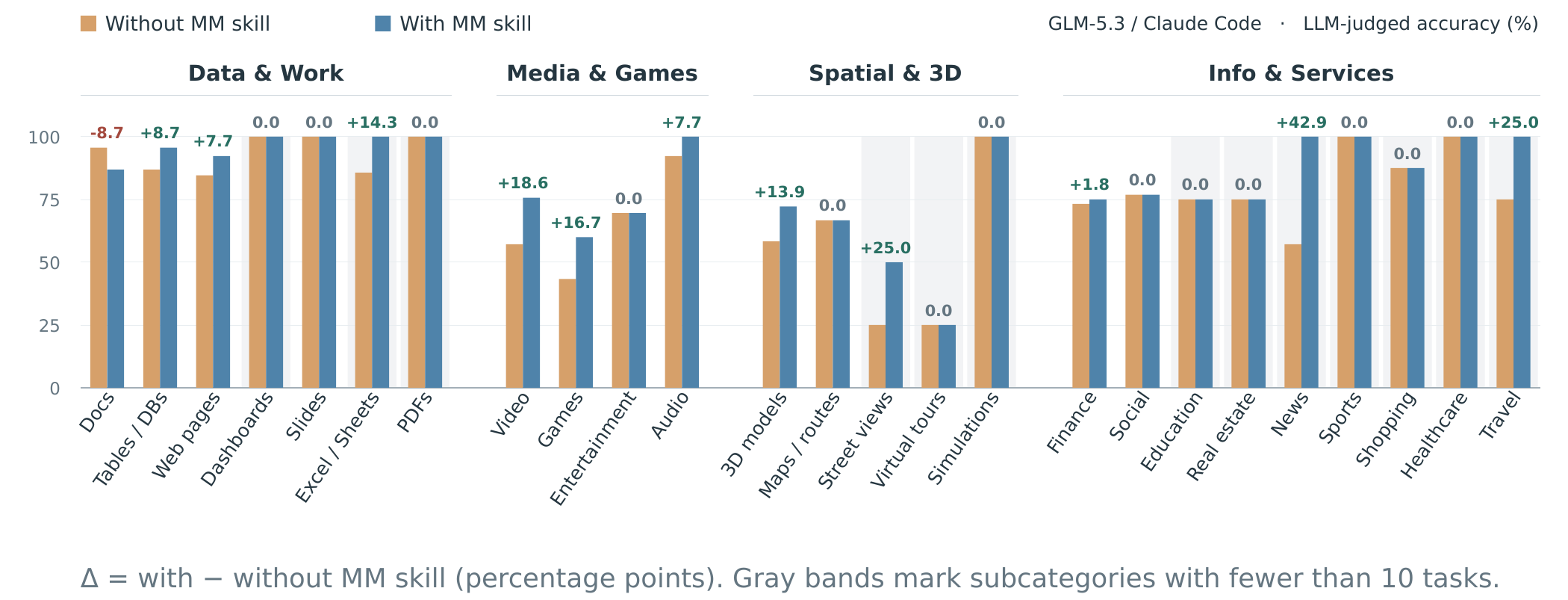}
\caption{\textbf{Multimodal skill comparison by content type on \benchsubset{}.} Exact match (top) and LLM-judged accuracy (bottom) for GLM-5.3 with Claude Code. Each pair compares the same tasks without and with the skill. Labels show the difference in percentage points (with minus without). Gray bands mark subcategories with fewer than 10 tasks.}
\label{fig:glm_mm_categories}
\end{figure*}

Fig.~\ref{fig:glm_mm_categories} compares GLM-5.3 with and without the multimodal skill across 25 subcategories of \benchsubset{}. Both settings use Claude Code and the same 400 tasks. The gains are concentrated in Video, Games, and 3D models. Together, these categories account for 17 of the 21 net additional exact matches and 23 of the 32 net additional semantically correct answers. Other categories change less, and Docs loses two correct answers under both metrics. In these runs, the aggregate improvement therefore reflects gains in specific content types.

For Audio, LLM-judged accuracy rises from 92.31\% to 100.00\% across 13 tasks, while EM remains at 92.31\%. The unchanged EM thus masks a net gain of one semantically correct answer. Percentage-point changes should also be read alongside category size. For example, the gains in News and Street views correspond to three additional successes among seven tasks and one among four, respectively. The plots mark categories with fewer than 10 tasks to make these small denominators explicit.

\subsection{Run-to-Run Stability}
\label{sec:reliability}

In Table~\ref{tab:reliability}, all reported standard deviations for EM and LLM-judged accuracy are below one percentage point. Aggregate accuracy varies little across the observed runs, although individual tasks may still succeed inconsistently. Costs slightly vary when scores remain similar. A stable aggregate score therefore does not imply stable resource use. These summaries do not separate the effects of exploration paths, caching, and API retries on cost.

\begin{table*}[!tp]
\centering\small
\caption{\textbf{Repeated-run results.} DS-V4.1-Flash and GPT-6.1-Sol each use five runs on each benchmark. All values are mean $\pm$ sample standard deviation (SD), using $n=5$ and denominator $n-1=4$. DeepSeek costs use peak pricing.}
\label{tab:reliability}
\setlength{\tabcolsep}{3.5pt}
\begin{tabular}{@{}lllccc@{}}\toprule
LLM & Harness & Benchmark & EM (\%) & Judge (\%) & Cost (\$)\\\midrule
\csname @@input\endcsname tables/repeat_summary_rows.tex
\bottomrule\end{tabular}
\end{table*}

\subsection{Task-Level Outcome Changes}
\label{sec:paired_categories}
Similar aggregate scores can come from different sets of successful tasks. On \bench{}, DS-V4.1-Flash with Claude Code and GPT-6.1-Sol with Codex differ on 91 semantic outcomes, although their totals differ by only nine successes. Overall accuracy alone does not show which tasks each system can solve.

The multimodal skill comparison shows a similar pattern. On \benchsubset{}, enabling the skill for DS-V4.1-Flash yields a net gain of five semantic successes, but the two settings differ on 33 tasks. The net gain therefore captures only part of the change in task outcomes. The executions took place on different dates, so the differences cannot be attributed solely to the skill. Execution variability and changes to live websites may also contribute.

\section{Trajectory Analysis and Case Studies}
\label{sec:trajectory_cases}
The cases below illustrate the six failure patterns (F1--F6) and three success patterns (S1--S3) in Section~\ref{sec:behavior}. We use selected trajectories from the full-set evaluations. Figures summarize acquisition, inspection, verification, and submission while retaining the selected step numbers. Images show recorded observations. Captions identify diagrams and tables reconstructed from tool outputs. These cases illustrate possible mechanisms. They do not measure how often the mechanisms occur or isolate their causal effects. Each failure figure pairs a failed run above a successful run of the same task. Red and green mark their respective outcomes. The runs may differ in model and execution date.

\subsection{Failure Patterns}
\label{sec:postaccess_cases}
\begin{figure*}[!tp]
\centering
\includegraphics[width=\linewidth]{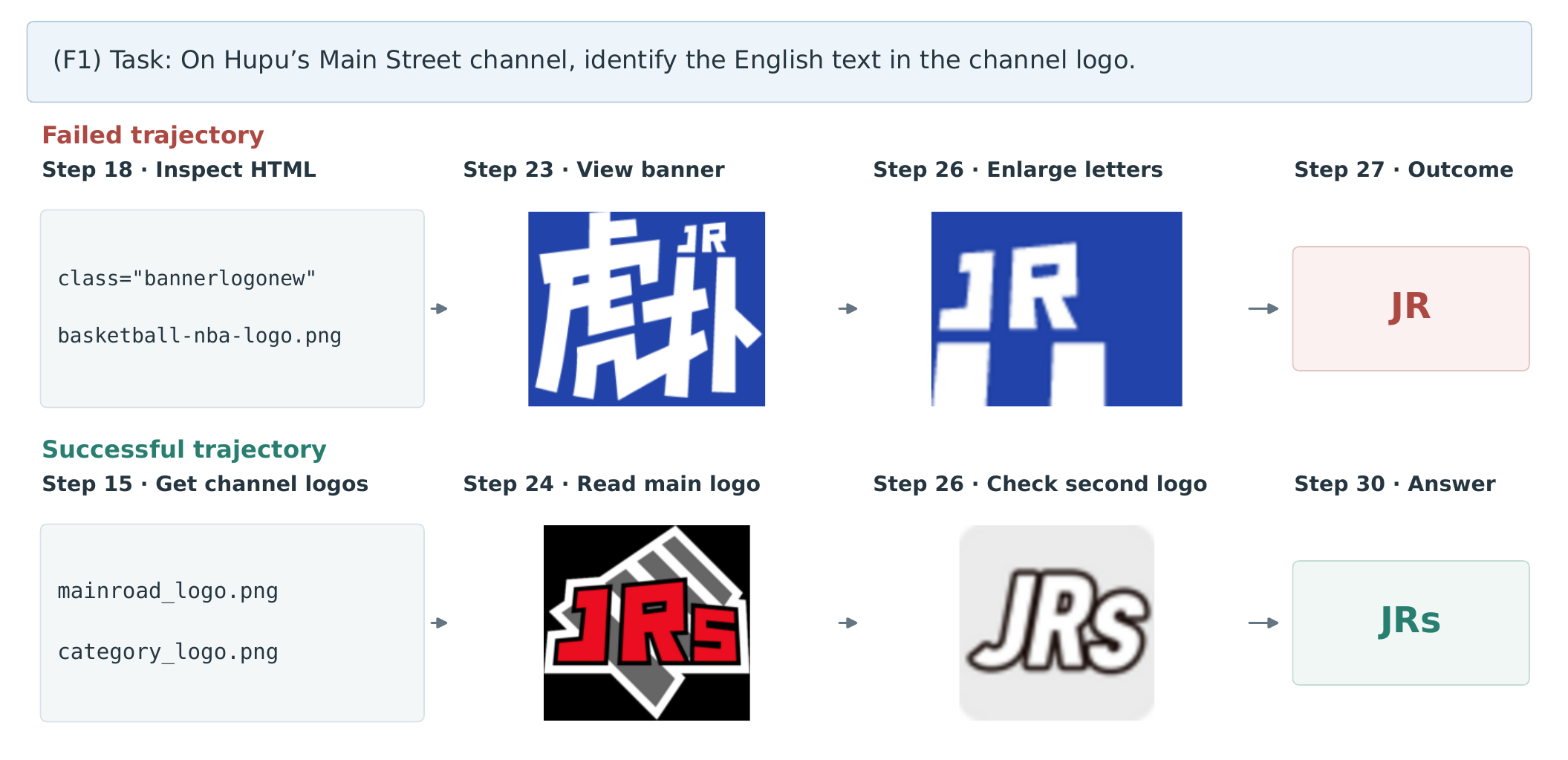}
\caption{\textbf{F1: Wrong evidence selection.} Failed: Qwen3.8-flash with Claude Code. Successful: DS-V4.1-Flash with Claude Code. The failed run follows the site-header image, while the successful run inspects channel-specific logos. Images and HTML excerpts come from their respective trajectories.}
\label{fig:pattern_target}
\end{figure*}

\noindent\textbf{F1. Wrong evidence selection.}
A Hupu task asks for the English text in a particular channel's logo. Qwen3.8-flash with Claude Code downloads and enlarges a site-wide banner, then returns the visible text, ``JR.'' DS-V4.1-Flash with Claude Code finds the requested channel logo and reads ``JRs'' (Fig.~\ref{fig:pattern_target}). The failed run reads a different image correctly. It does not verify that the image belongs to the requested channel. Preserving the image's role on the page could help agents check this association before attempting more detailed optical character recognition (OCR).

\begin{figure*}[!tp]
\centering
\includegraphics[width=\linewidth]{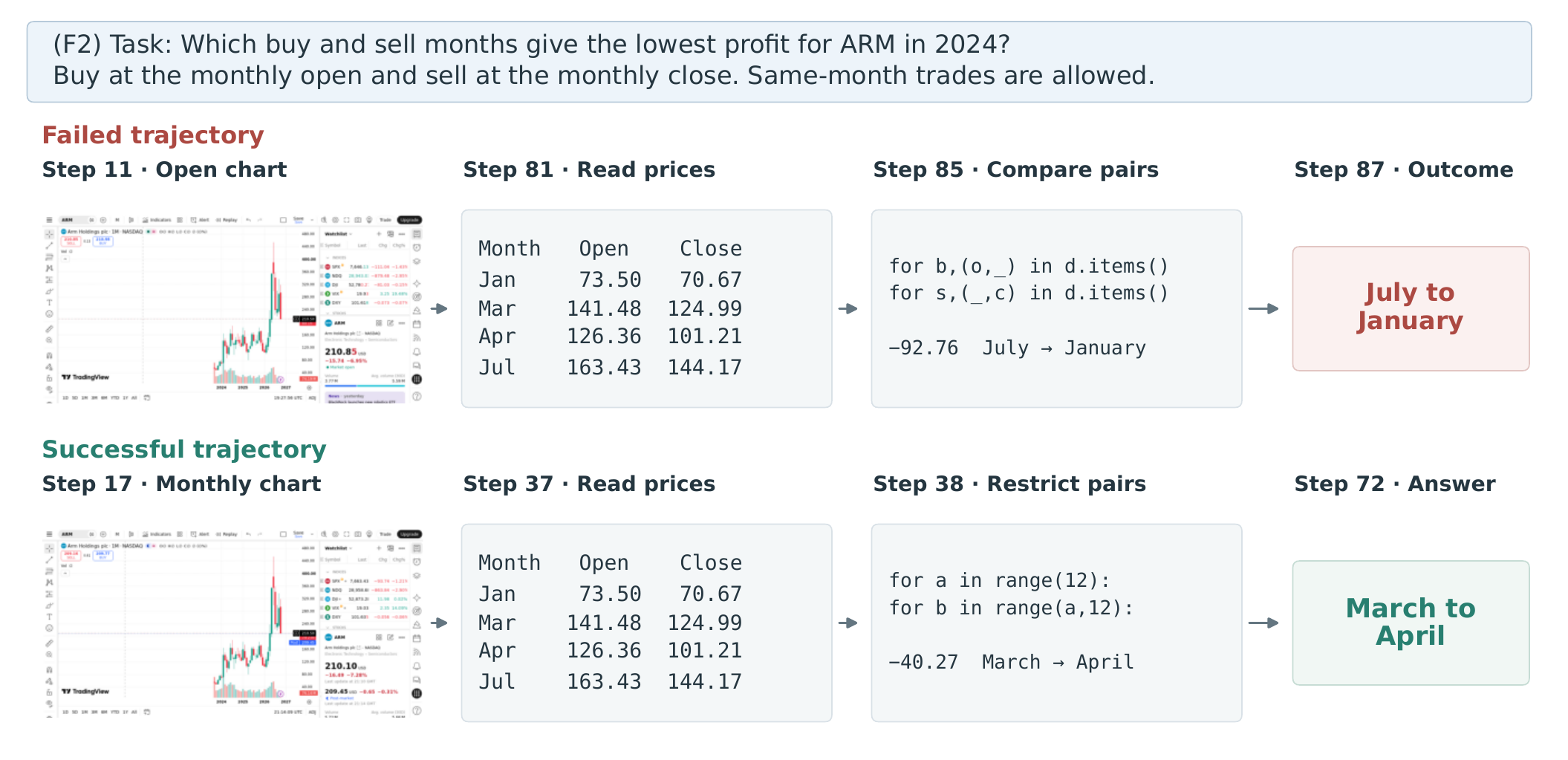}
\caption{\textbf{F2: Ignored task constraints.} Failed: GLM-5.3-FlashX with Claude Code. Successful: Claude Sonnet 5.5 with Claude Code. Both retrieve the same monthly prices. The failed run allows selling before buying, while the successful run restricts the sell month to be no earlier than the buy month. Prices and code are excerpted from tool records.}
\label{fig:pattern_constraints}
\end{figure*}

\noindent\textbf{F2. Ignored task constraints.}
A TradingView task asks for the buy and sell months that yield the lowest profit for ARM in 2024. Buying uses the monthly opening price, and selling uses the monthly closing price. Same-month trades are allowed. GLM-5.3-FlashX with Claude Code retrieves the prices but searches all 144 month pairs. It returns July to January, which permits selling before buying. Claude Sonnet 5.5 with Claude Code enforces the chronological order and returns March to April (Fig.~\ref{fig:pattern_constraints}). Both runs obtain the same prices. The failed computation omits a trading constraint, showing why task requirements must remain explicit during calculation.

\begin{figure*}[!tp]
\centering
\includegraphics[width=\linewidth]{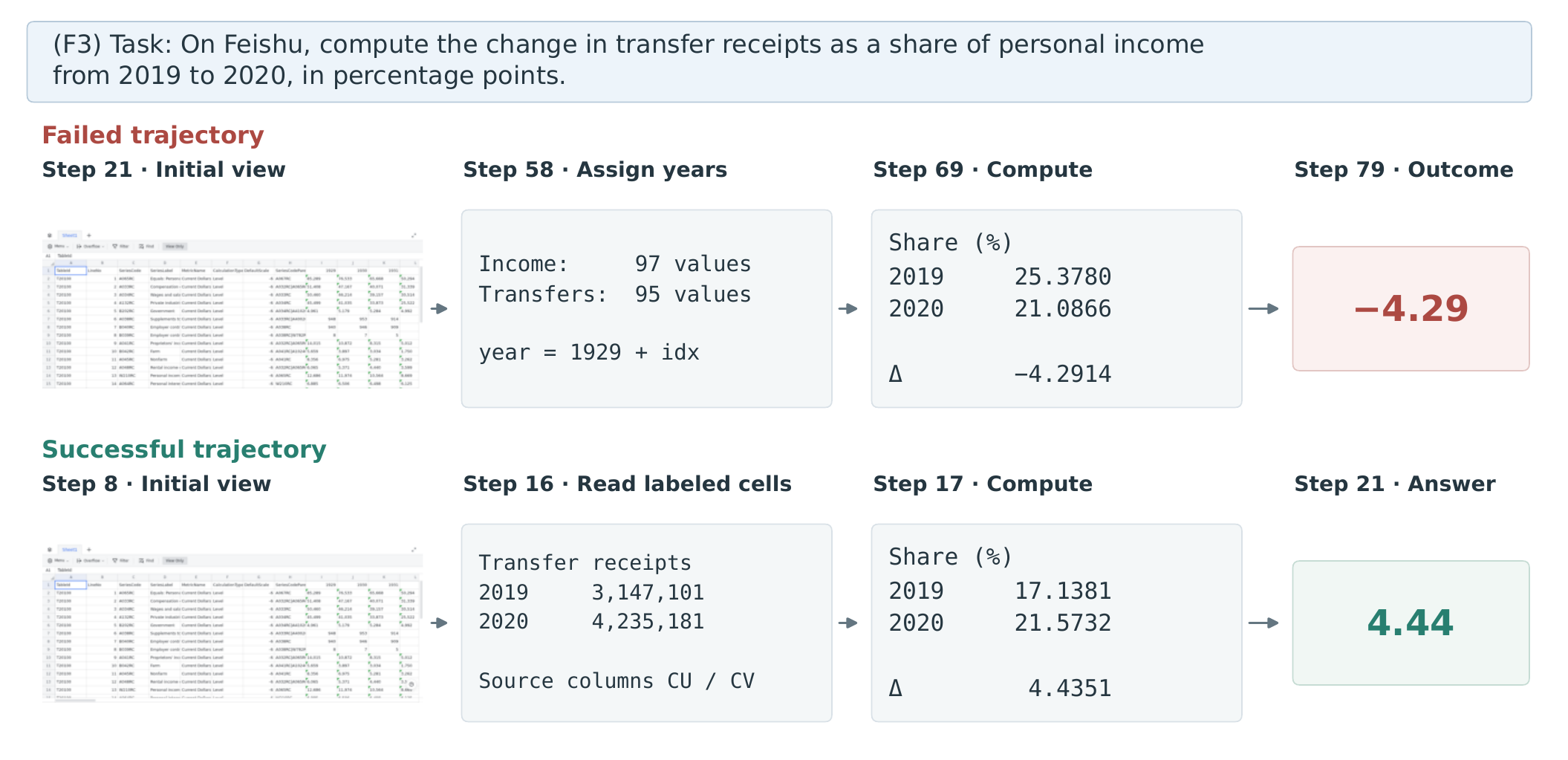}
\caption{\textbf{F3: Lost data structure.} Failed: GPT-5.6-Sol with Codex. Successful: GPT-6.1-Sol with Codex. Positional year assignments misalign the extracted values in the failed run. The successful run uses labeled source columns. Intermediate values are rounded for readability.}
\label{fig:pattern_structure}
\end{figure*}

\noindent\textbf{F3. Lost data structure.}
A Feishu task asks how transfer receipts as a share of personal income changed between 2019 and 2020. GPT-5.6-Sol with Codex extracts numeric strings from encoded rows. It assigns years by adding each value's position to 1929. The extracted sequences contain 97 and 95 values, yet the agent applies the same positional rule to both. Values are assigned to the wrong years, producing $-4.29$ percentage points. GPT-6.1-Sol with Codex reads the source year headers and cell coordinates and obtains the reference answer, $4.44$ percentage points (Fig.~\ref{fig:pattern_structure}). This case shows why extraction must preserve row and column associations before calculation.

\begin{figure*}[!tp]
\centering
\includegraphics[width=\linewidth]{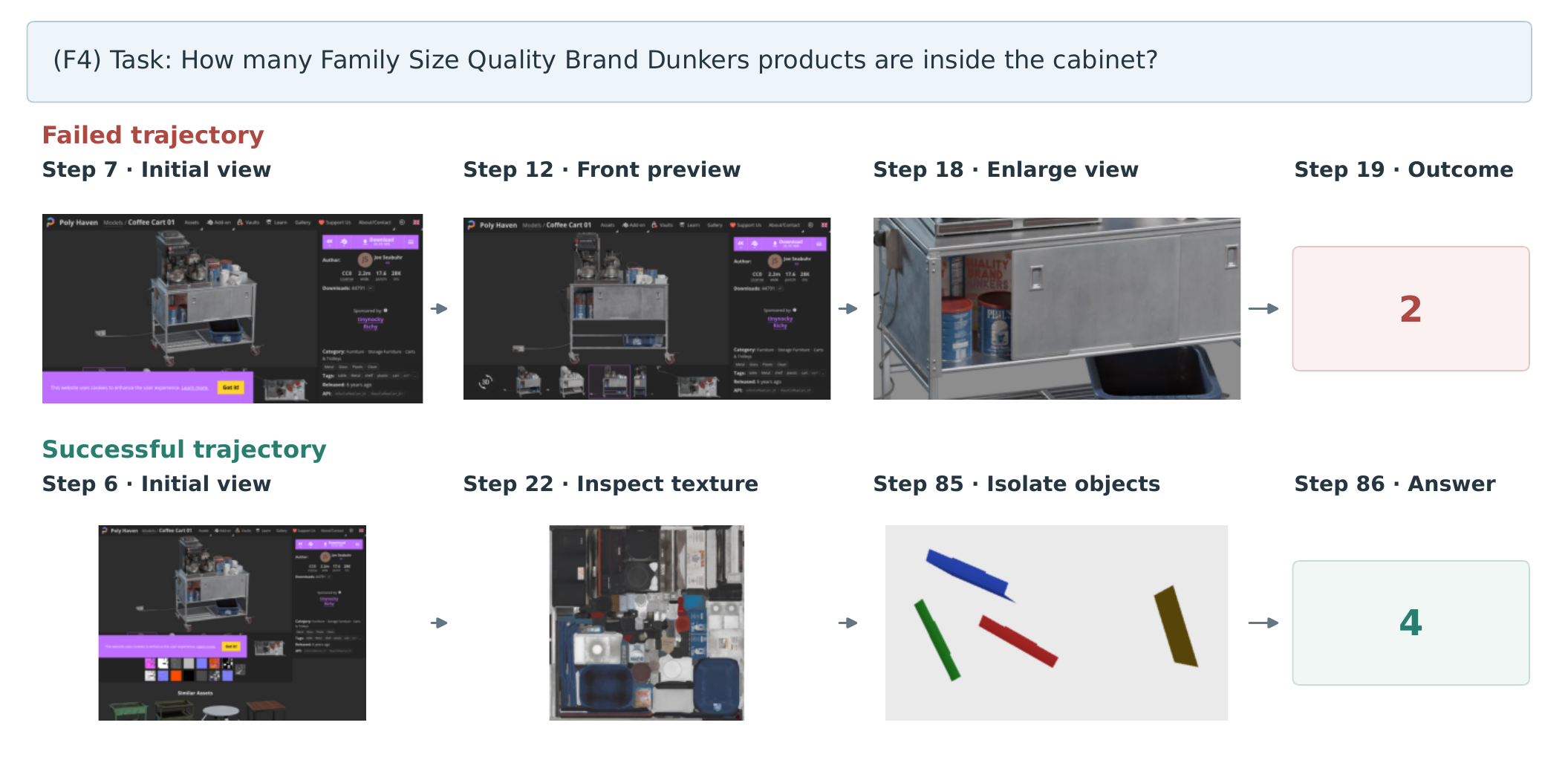}
\caption{\textbf{F4: Incomplete coverage.} Failed: GPT-6.1-Sol with Codex. Successful: DS-V4.1-Flash with Claude Code. Enlarging previews leaves the cabinet interior occluded. The successful run inspects the source texture and isolates four matching box groups. Its isolated-object view was produced during that execution.}
\label{fig:failure_cabinet}
\end{figure*}

\noindent\textbf{F4. Incomplete coverage.}
A Poly Haven task asks how many instances of a specified product are inside a cabinet. GPT-6.1-Sol with Codex enlarges front and primary previews. The door and foreground objects still obscure the interior when it answers 2 instead of 4. DS-V4.1-Flash with Claude Code downloads the asset and isolates four matching box groups (Fig.~\ref{fig:failure_cabinet}). The contrast supports unresolved occlusion as a possible explanation for the failure. Enlarging visible details does not reveal hidden objects. Before reporting a complete count, an agent should check which regions remain unobserved.

\begin{figure*}[!tp]
\centering
\includegraphics[width=\linewidth]{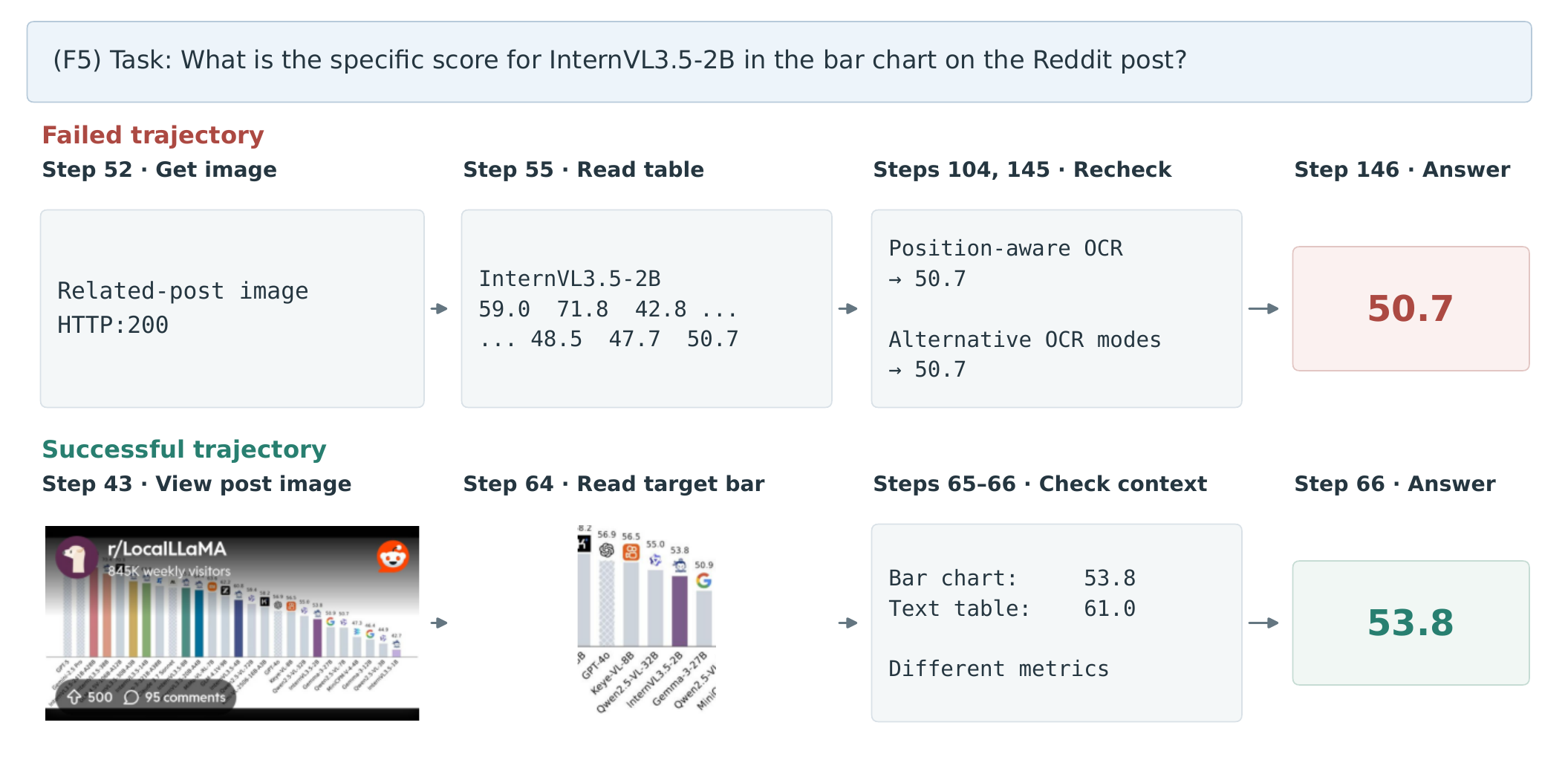}
\caption{\textbf{F5: Uninformative verification.} Failed: DS-V4-Pro with Claude Code. Successful: MiMo-V2.6-Pro with Claude Code. Repeated OCR confirms a table value without checking the requested chart. The successful run reads the target bar and distinguishes it from a separate table metric. Text panels summarize the original records.}
\label{fig:pattern_verification}
\end{figure*}

\noindent\textbf{F5. Uninformative verification.}
A Reddit task asks for InternVL3.5-2B's score in a bar chart. DS-V4-Pro with Claude Code selects a benchmark-table row and repeatedly checks its value. It crops the row, uses position-aware OCR, and tries alternative OCR modes. These checks agree on 50.7 but do not establish that the table is the requested chart. MiMo-V2.6-Pro with Claude Code finds the bar chart and reads 53.8 (Fig.~\ref{fig:pattern_verification}). Wrong evidence selection and uninformative verification occur together here. Repeated readings reinforce the same answer without testing whether the source matches the task. Verification should target that unresolved question.

\begin{figure*}[!tp]
\centering
\includegraphics[width=\linewidth]{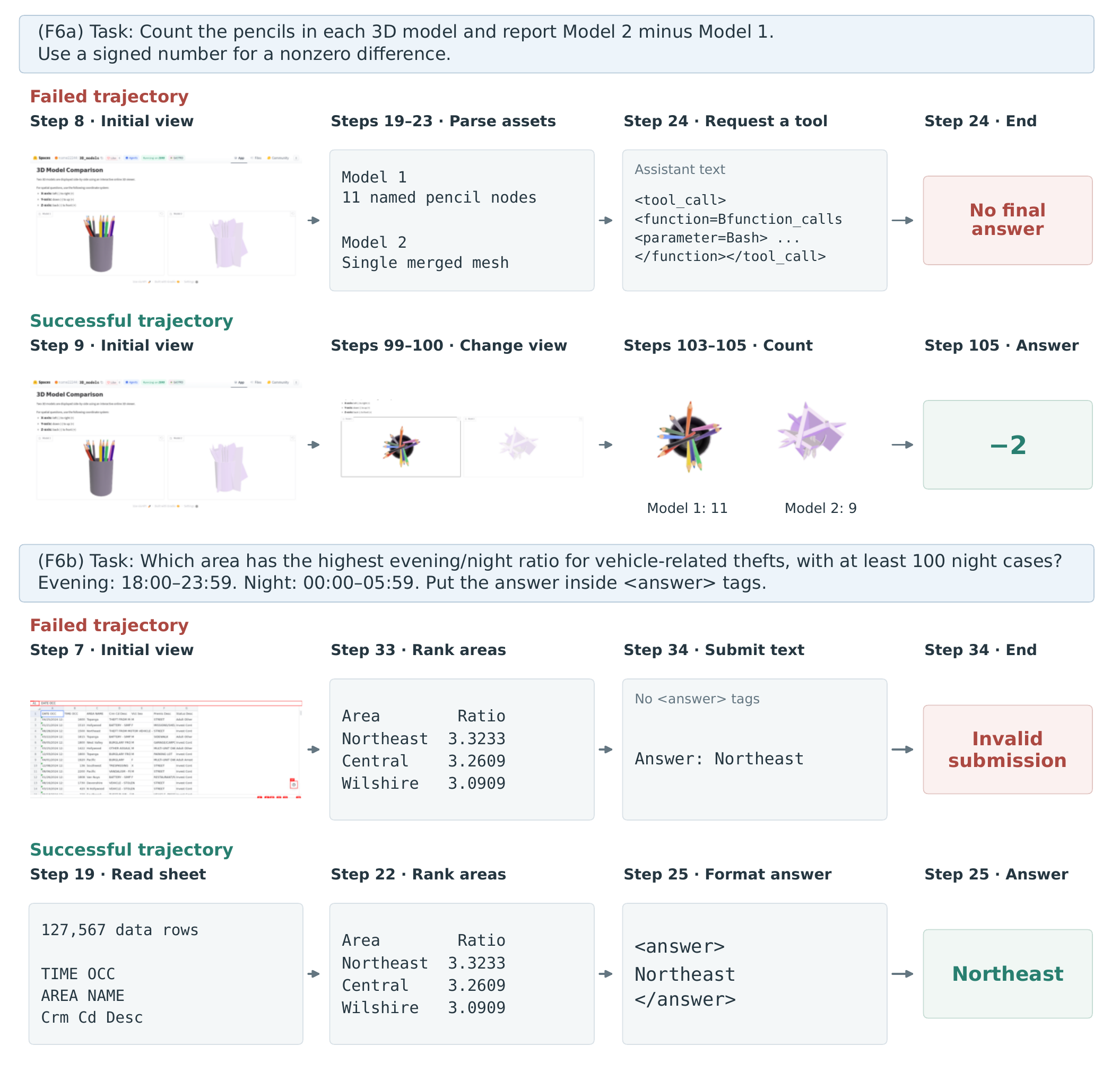}
\caption{\textbf{F6: Execution or submission failures.} (a) MiMo-V2.6-Flash with Claude Code emits a tool request as ordinary text and stops without an answer. Claude Sonnet 5.5 with Claude Code executes further viewer actions and counts the pencils. (b) Qwen3.8-max and Qwen3.8-flash, both with Claude Code, identify Northeast. Only the latter submits the required answer tags. Each pair uses the same task. Images, messages, and outputs come from the corresponding executions.}
\label{fig:pattern_execution}
\end{figure*}

\noindent\textbf{F6. Execution or submission failures.}
Two trajectories show failures at execution and submission (Fig.~\ref{fig:pattern_execution}). In a 3D pencil-counting task, MiMo-V2.6-Flash with Claude Code writes a tool request as ordinary assistant text. The request is not executed, and no final answer follows. In a Feishu aggregation task, Qwen3.8-max with Claude Code computes Northeast, the reference answer. Its response omits the required \texttt{<answer>} tags and is therefore invalid. The successful comparisons show executed viewer actions that reveal both pencil counts and a correctly formatted submission of the computed area. Harnesses can check that tool requests receive execution results and that final answers satisfy the required format before ending a task.

\subsection{Success Patterns}

\noindent\textbf{S1. Structured computation.}
The agent reads the requested years from the source column headers and calculates each year's share using the corresponding cells. It then inspects those columns and returns the rounded change. Preserving cell associations makes the calculation directly checkable.

\noindent\textbf{S2. Localized fact extraction.}
The agent seeks through the video to locate the relevant segment, then reads the requested name from on-screen text. Selected frames provide the context and the requested fact without requiring exhaustive temporal tracking.

\noindent\textbf{S3. Source-asset analysis.}
The agent downloads the requested asset and reads the named objects' coordinates and transforms. It calculates their distance using the asset's unit scale. The answer follows from explicit geometric data rather than an estimate from the rendered view.

\begin{figure*}[!tp]
\centering
\includegraphics[width=\linewidth]{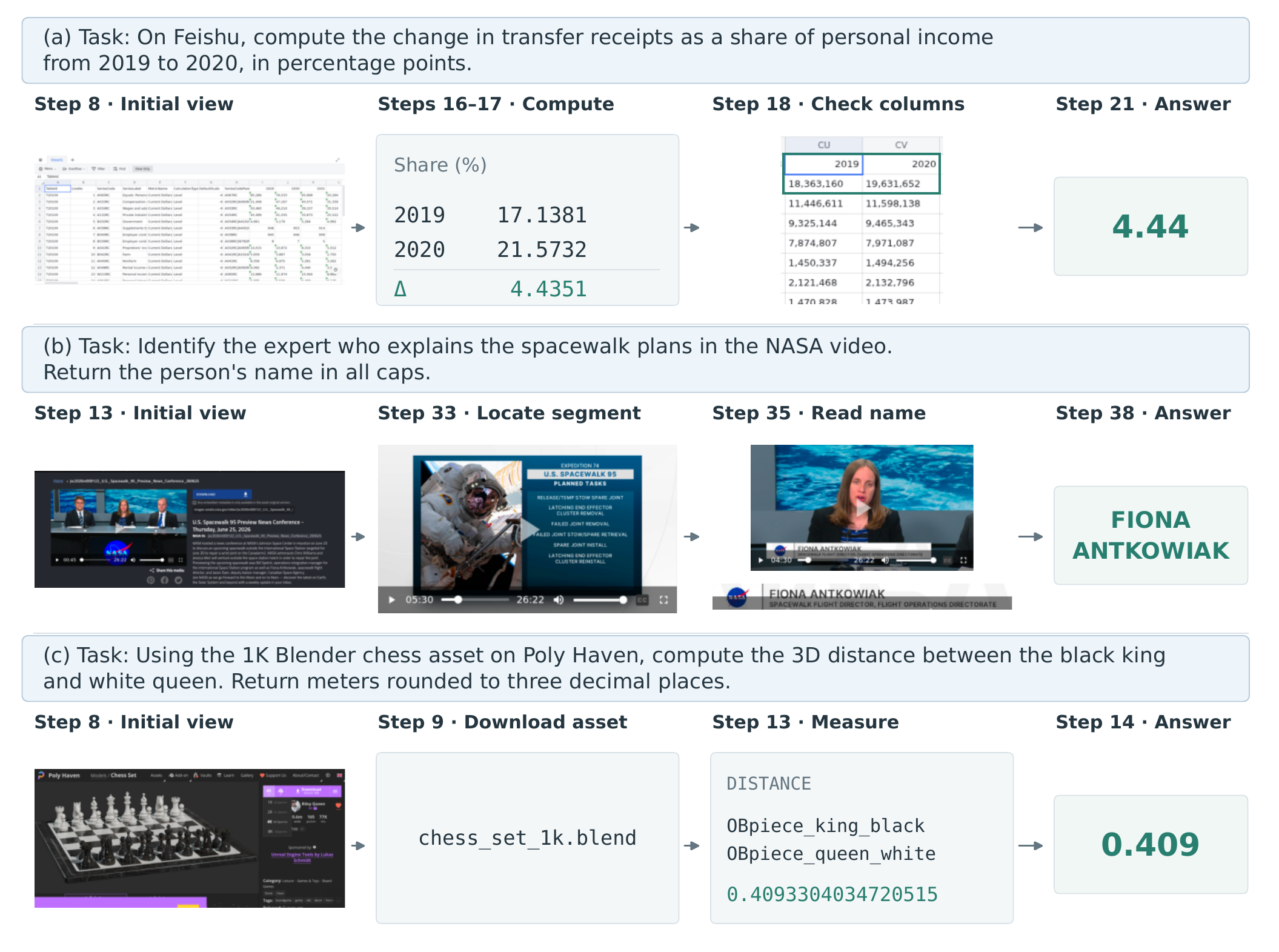}
\caption{\textbf{Successful trajectories with GPT-6.1-Sol and Codex.} (a) Structured computation. (b) Localized fact extraction. (c) Source-asset analysis. Screenshots and tool outputs come from the corresponding executions. Outputs are shortened and intermediate values rounded for readability. Step numbers and final answers follow the original records.}
\label{fig:pattern_successes}
\end{figure*}

Fig.~\ref{fig:pattern_successes} follows successful trajectories from recorded page or media views through key observations or tool outputs to the final answer.

\begin{figure*}[!tp]
\centering
\includegraphics[width=\linewidth]{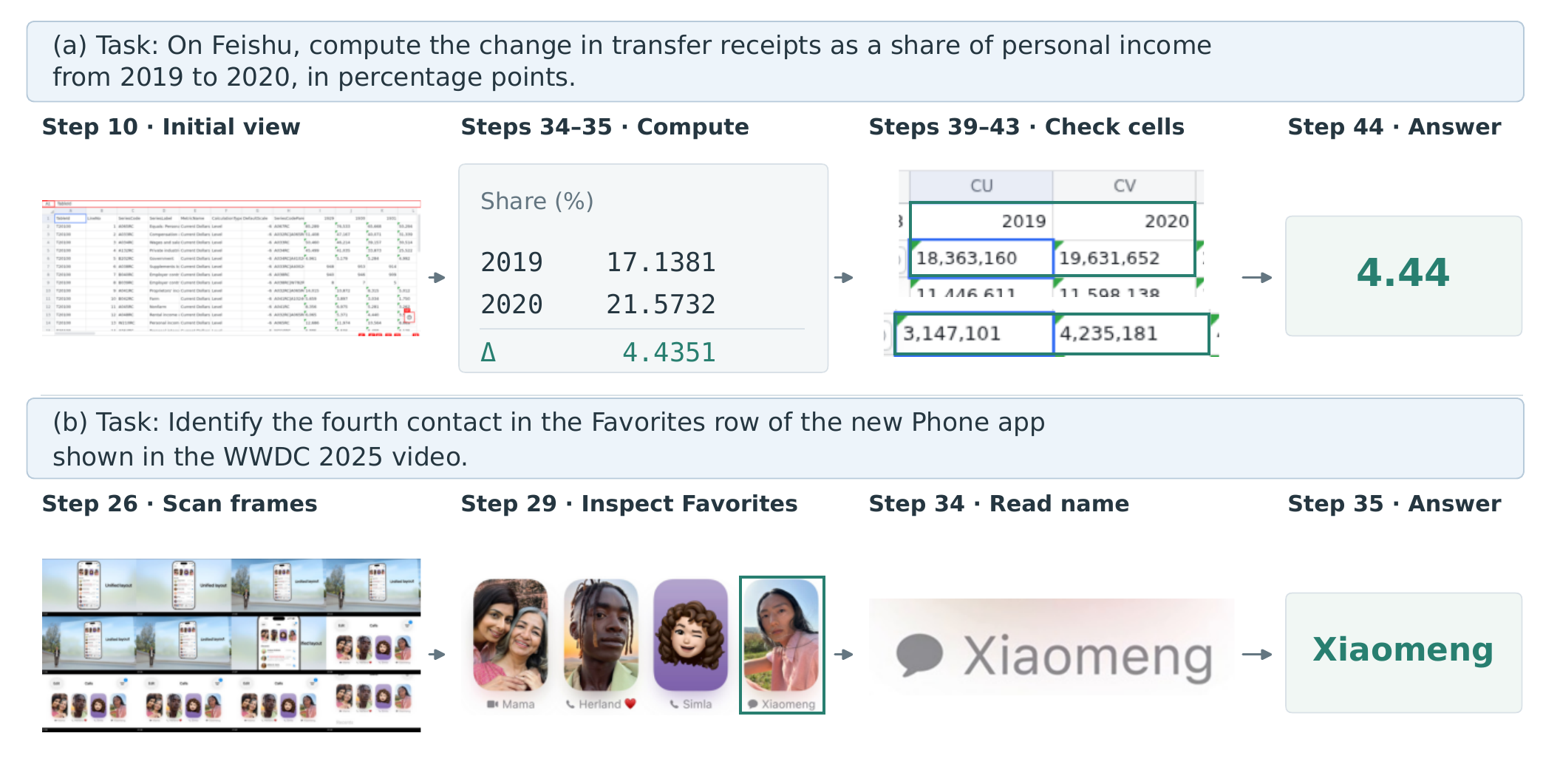}
\caption{\textbf{Successful trajectories with DS-V4.1-Flash and Claude Code.} (a) Structured computation. (b) Localized fact extraction. All images come from the corresponding executions, including the frame overview and enlarged name crop produced by the agent. Numeric outputs are shortened and rounded for readability. Final answers are preserved.}
\label{fig:pattern_successes_deepseek}
\end{figure*}

Fig.~\ref{fig:pattern_successes_deepseek} presents successful trajectories with DS-V4.1-Flash and Claude Code.

\end{document}